\documentclass[letterpaper, 10 pt, conference]{ieeeconf}  

\IEEEoverridecommandlockouts                

\usepackage{cite}
\usepackage{amsmath,amssymb,amsfonts}
\usepackage{algorithm} 
\usepackage{algpseudocode} 
\usepackage{graphicx}
\usepackage{textcomp}
\usepackage{xcolor}
\usepackage{booktabs} 
\usepackage{bbding}
\usepackage{makecell}
\usepackage{pifont}
\usepackage{threeparttable}
\usepackage{cuted}
\usepackage{multirow}
\usepackage{capt-of}

\begin{document}

\title{
Efficient Graph-based Tactile Processing with Canonical Marker Coding
}

\author{Kaichen Shi, Silvia Terrile, Wenlong Du, Haoran Li, Nathan F. Lepora, Efi Psomopoulou
\thanks{EP and NL were supported by the Horizon Europe research and innovation program under grant agreement No. 101120823 (MANiBOT). EP, KS, ST and NL were also supported by the Royal Society International Collaboration Awards (South Korea). NL was also supported by an award from ARIA on `Democratising Hardware And Control For Robot Dexterity.}
\thanks{Kaichen Shi, Wenlong Du, Silvia Terrile, Efi Psomopoulou, and Nathan Lepora are with the School of Engineering Mathematics and Technology, and Bristol Robotics Laboratory, University of Bristol, Bristol, U.K.}
\thanks{Haoran Li is with the School of Robotics, Xi'an Jiaotong-Liverpool University, Suzhou, China.~(\textit{Corresponding Author: Efi Psomopoulou, email: efi.psomopoulou@bristol.ac.uk).}}
}

\maketitle
\thispagestyle{empty}
\pagestyle{empty}

\begin{strip} 
    \par\vspace{-7em}
    \centering
    \includegraphics[width = 0.99\textwidth]{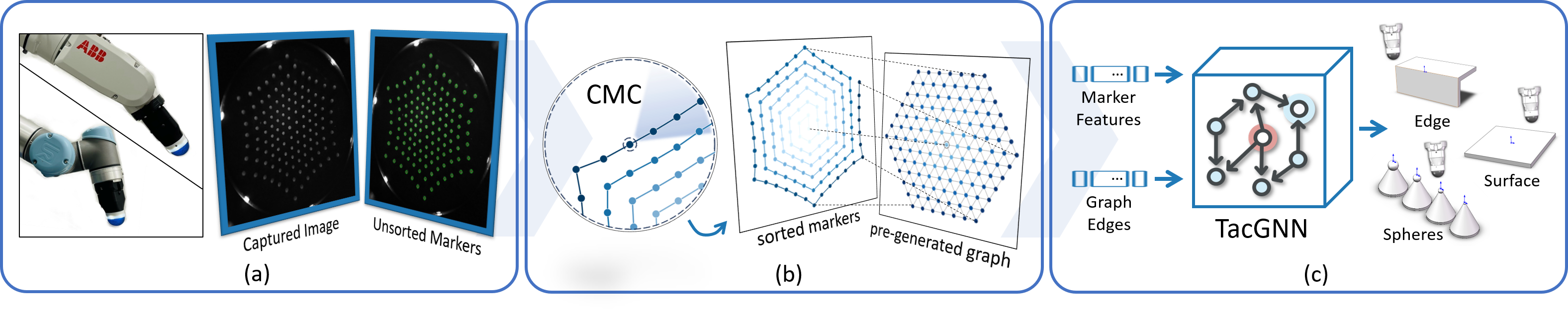}
    \vspace{-1em}
    \captionof{figure}{(a) The tactile image frame captured by the TacTip sensor mounting on the robot arm is passed to a blob detector, which returns unordered marker features. (b) The proposed Canonical Marker Coding (CMC) assigns each marker a index according to its position and local geometric relationships; the coded markers are mapped to a fixed edge graph. (c) The mapped marker features and edge graph input into the proposed TacGNN, a graph neural network optimised for marker-based tactile sensing applications. In this experiment, the predicted results are pose estimates under different contact conditions.}
    \label{fig:pipeline}
\end{strip}

\begin{abstract}
Graph-based processing methods are a natural fit for the discrete marker features of marker-vision-based tactile sensor (marker-VBTS). However, current methods assign each marker an index from its previous reference or need a real-time mesh generation, which stands in the way of an efficient single-frame graph-construction strategy. At the same time, graph neural networks (GNNs) depend on both node features and edge relations, and this extra layer of data processing has limited their exploration in marker-VBTS applications. To fill these gaps, we proposed Canonical Marker Coding (CMC), which decomposes the marker array through local geometric search within $0.67$--$1.69\,\mathrm{ms}$, achieving $100\%$ success rate under normal large-deformation contact conditions without the need for any frame history. We also proposed TacGNN, a GNN model optimised specifically for marker-VBTS processing, which surpasses the accuracy of image-based approaches on the pose estimation tasks using only marker locations. The full TacGNN prediction pipeline from image acquisition to predicted contact pose runs at $260$ frames per second (FPS). Overall, our work provides an efficient solution for marker-based tactile sensing and analysis, pointing to graph-based processing as an alternative within tactile intelligence.
\end{abstract}

\section{Introduction}
\label{sec:intro}

Tactile sensing is an essential element of autonomous dexterous manipulation. Vision-based tactile sensors (VBTS) convert the mechanical deformation of a soft contact medium into an image, providing robots with high-resolution contact perception \cite{kappassov2015tactile}. The marker-vision-based tactile sensor (marker-VBTS) is the most widely adopted strategy for extracting this deformation using a pattern of markers embedded in the elastomer. Markers have been central to VBTS since its earliest designs: GelForce inferred three-dimensional traction fields from the relative displacement of two marker layers \cite{kamiyama2005vision}, and the TacTip biomimetic sensors use papillae-shaped markers attached to the underside \cite{lepora2021soft, ward2018tactip}. The displacement of markers represents the deformation of the elastomer under contact and the papillaie-shaped markers can amplify contact properties such as force, shape, and slip~\cite{li2025classification}.

A graph is the most basic form for carrying collective marker information: each node holds a marker's features, such as its location, and each edge specifies that marker's neighbours. The neighbourships should remain unchanged regardless of how the markers are displaced. This raises the problem of tracking each marker consistently across frames, since the marker information returned by conventional blob detection is unordered. Li et al.'s review notes that markers can be lost or overlap under severe distortion~\cite{li2023marker}, and existing tracking methods that depend on a historical reference frame propagate such a failure forward into subsequent frames. Because an marker-VBTS's marker-array structure is a known ring layout, a canonical coding method built on this structure should in principle be feasible, mapping each marker to its index in the graph; to our knowledge, however, no existing study has adopted such an approach without graph construction. Once the graph is constructed, graph-based deep learning methods, graph neural networks (GNNs) \cite{scarselli2008graph}, draw on the representational power of deep learning to infer tactile information from it. However, GNN models remain underused in marker-VBTS: existing methods \cite{fan2023tacvgnn, fan2022graph, sajwani2023tactigraph} rely on models built around the basic graph convolution (GC) operator, GCNConv~\cite{kipf2016semi}. Whether this is the most-suitable GC operator for processing marker features remains unclear. Other model-related questions, such as the selection of node features, GNN architecture, and training hyperparameters, likewise remain unexplored.

We therefore optimised the application of marker-VBTS using graph-based methods from marker information extraction and processing through to GNN model design. We validated these contributions on the TacTip family of sensors within marker-VBTS, using four datasets covering three contact surfaces and three marker arrays to demonstrate broad adaptability. The labels in the datasets are the contact poses for these surfaces. Our experiments confirmed that our coding method and GNN model deliver state-of-the-art performance, and the complete prediction pipeline achieves $260$ frames per second, which fully meets real-time prediction requirements of current VBTSs. Our main contributions include:

\begin{itemize}
\item We optimised the processing pipeline for training a GNN model on marker features, coupling blob detection and static marker coding to map node features onto a pre-constructed graph, achieving faster processing. We also designed ablation studies which demonstrate that these changes improved model prediction accuracy.
\item We proposed Canonical Marker Coding (CMC), a static marker coding algorithm based on known marker-array information. Its per-frame coding time is only $0.6$--$1.7\,\mathrm{ms}$, and it is robust to large deformation.
\item We proposed a new GNN model, TacGNN, which is built around a new GC operator, TacConv, and optimised in its input features, architecture, and hyperparameters for marker-based tactile sensing. We compare TacGNN against existing GNN models applied to marker-VBTS, as well as convolutional neural networks (CNNs) and fully-connected networks (FCNs), and conduct ablation studies to validate the effectiveness of these optimisations.
\end{itemize}

\section{Related Work}
\label{sec:relatedwork}



\subsection{Marker Detection and Tracking in marker-VBTS}
\label{sec:tracking}

Marker detection followed by tracking is the standard pipeline to extract marker features for various tasks, not only constructing graphs. Blob detection is one of the most popular approaches for marker detection, including contour detection, SimpleBlobDetector, difference-of-Gaussian, and Determinant of Hessian, with the appropriate choice depending on the specific sensor's image characteristics \cite{dong2017improved, li2023marker, lu2025stereotactip}. 
Meanwhile, commonly used strategies for tracking include nearest-neighbour matching \cite{ma2019dense, li2023marker}, sparse optical flow \cite{abad2020low, gandhi2024head}, and mesh-based Delaunay-Triangulation-Ring-Coding (DTRC) \cite{lu2025stereotactip}. The first two rely on historical marker states, so errors or mismatches from previous frames propagate forward, which introduces ambiguity and fails to leverage the pre-designed geometry of the marker array. DTRC is designed for binocular marker registration, which applies the Delaunay triangulation to generate edge connections between markers. The number of edges can be used to infer the layer of markers and subsequently assign an encoding to each marker. But it produces different graphs depending on the spatial positions of the markers, and incurs higher computational costs.

\subsection{Graph-Based Representation Learning in Tactile Sensing}

The message-passing mechanism and the shared node weights of GNNs allow them to operate without a fixed input length or ordering, and provide great flexibility. The common application case dispenses with explicit tracking altogether and instead constructs a graph directly from a single frame's marker positions using a mesh-generation algorithm such as kNN or Delaunay triangulation \cite{fan2022graph, gu2020tactilesgnet}. However, this practice disrupts the markers' original neighbourships (edges) under large deformation. Each marker's set of neighbours should remain fixed which has been validated in MeshGraphNets which enforces consistent edge relations throughout a simulation rollout \cite{pfaff2021learning}. The input marker features of GNN models must necessarily include positional information, and Tac-VGNN \cite{fan2023tacvgnn} has additionally explored features of area derived from Voronoi cells, which are the polygonal regions formed by partitioning the marker plane such that each cell's area reflects how densely markers are distributed in its neighbourhood. However, which node features and which GNN architecture, are most effective for marker-based tactile graphs have not been compared across this body of work.

\section{Methodology}
\label{sec:methodology}

\begin{table*}[]
\centering
\caption{\upshape Dataset configurations.}
\label{tab:dataset_config}
\begin{threeparttable}
\begin{tabular}{lllllll}
\toprule
Name & Robot & Contact & Marker Nums & Marker Array & Predictive labels and ranges& Size \\
\midrule
ABB-Edge & ABB & Edge     & 127 & Hexagonal & $\mathbf{x}{:}\,[-5,5]$mm, $\mathbf{R_z}{:}\,[-45,45]^\circ$ & 10000 \\
ABB-Surf & ABB & Surface  & 127 & Hexagonal & $\mathbf{z}{:}\,[1,5]$mm, $\mathbf{R_x},\mathbf{R_y}{:}\,[-15,15]^\circ$ & 10000 \\
UR-Sph & UR  & Spheres  & 217 & Circular  & $\mathbf{x},\mathbf{y}{:}\,[-12.5,12.5]$mm & 5000  \\
UR-Surf & UR  & Surface  & 331 & Circular  & $\mathbf{z}{:}\,[2,6]$mm, $\mathbf{R_x},\mathbf{R_y}{:}\,[-15,15]^\circ$ & 5000  \\
\bottomrule
\end{tabular}
\end{threeparttable}
\end{table*}

\subsection{Overview} \label{sec:overview}
Fig.~\ref{fig:pipeline} shows the pipeline of pose prediction in marker-VBTS, including marker detection, graph construction and marker coding, GNN training and prediction. Let $I_t$ be the frame at time $t$. The connected-component (CC) blob detection method returns $N$ unordered marker centre positions $\mathbf{P}_t = \{\mathbf{p}_1, \dots, \mathbf{p}_N\}$, with $\mathbf{p}_i \in [0,1]^2$ in image coordinates normalised by the frame width and height. The graph data $\mathcal{G}_t = (\mathbf{X}_t, \mathcal{E})$ input to the GNN model requires node feature matrix $\mathbf{X}_t$  and a fixed graph which contains bidirectional edge index set $\mathcal{E}$ consistent with $\mathbf{X}_t$. The marker coding algorithm CMC assigns every marker an index code based on $\mathbf{P}_t$ to sort the original marker features to align with $\mathcal{E}$. The GNN model $f_{\boldsymbol{\theta}} : \mathcal{G}_t \mapsto \mathbf{y}_t$ is trained by supervised regression against a contact pose label $\mathbf{y}_t$ recorded by the robot arm. The datasets were collected using setups shown in Fig.~\ref{fig:pipeline}.a where TacTip sensors with different marker arrays were mounted on two robot arms and brought into contact with three object classes across four configurations (Table~\ref{tab:dataset_config}). These datasets were split into $80\%$ training sets and $20\%$ validation sets. The model was trained by Adam optimiser, and mean square loss (MSE) and the results were reported using mean absolute error (MAE) and standard deviation of MAE across 5-fold cross-validation. The experiment was run on a desktop with an Intel i7-8700 CPU and an Nvidia GTX 1660 GPU, using Ubuntu 22.04 and CUDA 13.0. Only model training used the GPU; data processing and inference were both run on the CPU.
 
 
 
\subsection{Graph Construction with Marker Coding}
\label{sec:marker-coding-graph}

\begin{figure}[]
    \centering
    \includegraphics[width=3.3in]{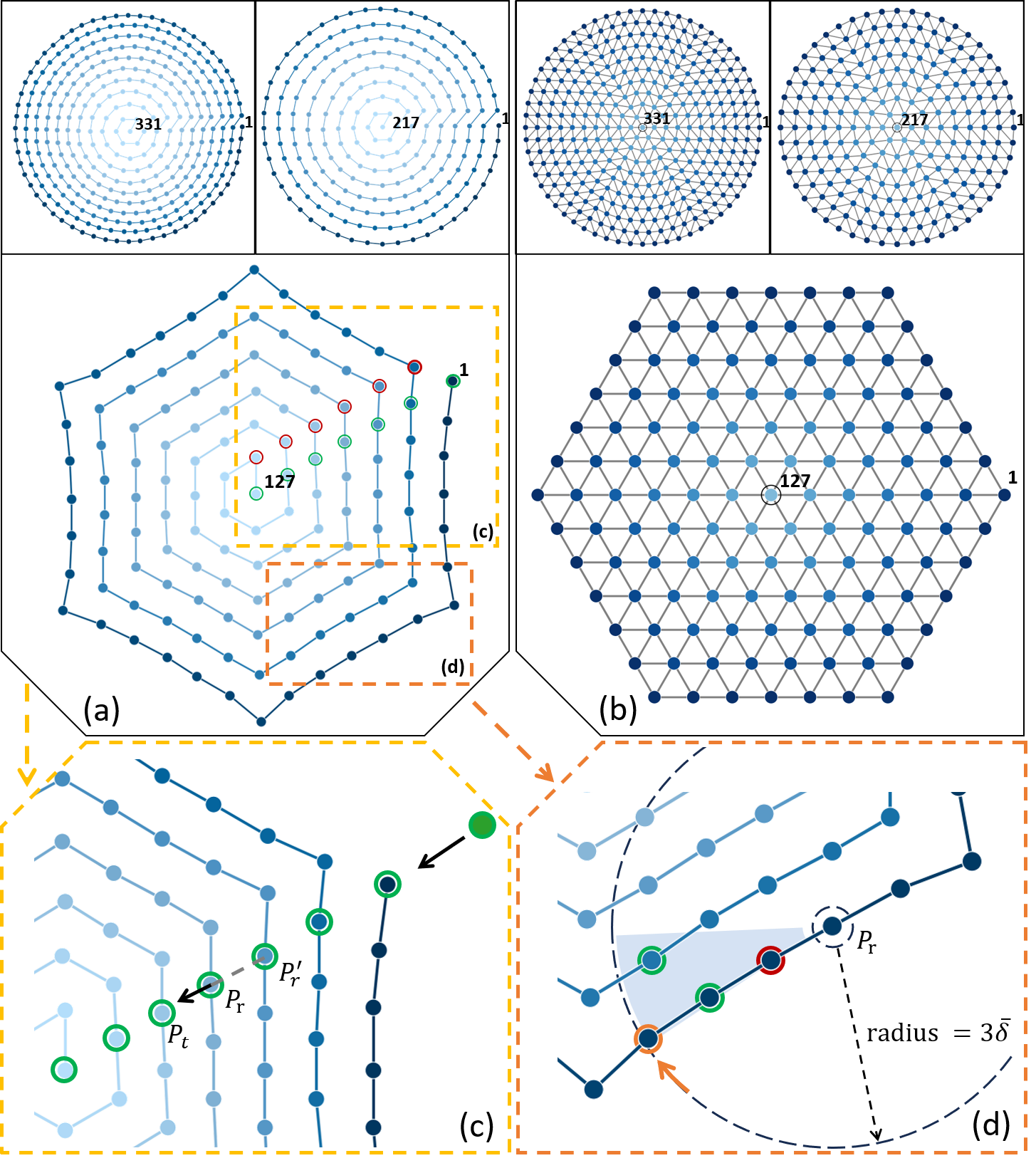}
    \caption{(a) Coded output for a hexagonal 127-marker array and circular 217- and 331-marker arrays; green outlines mark each ring's starting marker, red outlines mark its ending marker. (b) The corresponding precomputed graph: edges are computed once from the array's undeformed reference arrangement and reused unchanged across every sensing frame. (c) Search for a ring's starting marker. For the outermost ring, the reference direction $\hat{\mathbf{d}}_r$ comes from a virtual marker (solid green) placed at the user-defined starting angle ($\alpha\,=\,30^\circ$ here); for every subsequent ring, $\hat{\mathbf{d}}_r$ is set from the two preceding rings' starting markers. (d) Ring tracing: the sweep direction is outward from the array and the approved angular sector $\mathcal{D}$ (light blue) is generated by the marker (orange) that is encountered first; among the candidate markers this sector (each shown with a coloured outline), the one (red outline) closest to the reference marker $\mathbf{p}_r$ is selected as the target.}
    \label{fig:marker_sorting}
\end{figure}

The GNN's input at each frame is a data structure comprising a node feature matrix that specifies each node's attributes, together with an edge index that defines which nodes are connected to which. Because each marker array's layout is known in advance, a fixed graph $\mathcal{E}$ was generated once for each of the three marker arrays from their standard geometry (Fig.~\ref{fig:marker_sorting}.b). Edges between markers were computed by Delaunay triangulation applied to this undeformed layout, and the resulting graph is reused unchanged across every frame.

To sort each marker so that it matches its corresponding index in $\mathcal{E}$, the marker coding method, CMC, is proposed to assign every marker an index directly from its position $\mathbf{P}_t$, guided by the array's ring hierarchy and each ring's circular arrangement: rings are traversed from the outside inwards, markers within a ring are visited in a clockwise sense, and each located marker leaves the searching pool. 
The algorithm of CMC can be summarised as
\begin{equation}
\begin{aligned}
  \mathbf{p}_t &= \operatorname*{arg\,min}_{\mathbf{p} \,\in\, \mathcal{S}(\mathbf{p}_r)} \lVert \mathbf{p} - \mathbf{p}_r \rVert_2, \\
  \mathcal{S}(\mathbf{p}_r) &= \mathcal{B}(\mathbf{p}_r,\rho) \cap \mathcal{D}(\hat{\mathbf{d}}_r,\theta),
\end{aligned}
\label{eq:grc}
\end{equation}
where $\mathcal{S}$ is a search filter constrained by a region $\mathcal{B}$ and an angular sector $\mathcal{D}$. $\mathcal{B}$ contains $\mathbf{p}$ candidates within a region of radius $\rho = 3\bar{\delta}$ ($\bar{\delta}$ the average inter-marker spacing) centred on $\mathbf{p}_r$. $\mathcal{D}$ contains $\mathbf{p}$ candidates whose direction $\hat{\mathbf{d}}_{\mathbf{p}_r \to \mathbf{p}}$ is within the range $\theta = 20^\circ$ relative to an unit vector $\hat{\mathbf{d}}_r$, and the target marker is the nearest of these candidates by distance to $\mathbf{p}_r$.
 
The definition of $\hat{\mathbf{d}}_r$ differs between the two search modes described below:
 
\subsubsection{Searching the starting marker of a ring}
\begin{equation}
\hat{\mathbf{d}}_r = \widehat{\mathbf{p}_r - \mathbf{p}'_r}
\label{eq:start}
\end{equation}
where $\mathbf{p}_r$ and $\mathbf{p}'_r$ are the starting markers of the two previous rings. For the outermost ring there is no previous ring, so $\mathcal{D}$ is not applied and $\mathbf{p}_r$ is instead set to the normalised image-edge point corresponding to a user-defined starting angle (Fig.~\ref{fig:marker_sorting}.c). For every subsequent ring, $\hat{\mathbf{d}}_r$ points from $\mathbf{p}_r$ towards the centre of the marker array.
 
\subsubsection{Tracing a ring}
The target marker $\mathbf{p}_t$ is found from the most recently traced two markers $\mathbf{p}_{r}$,  $\mathbf{p}^\prime_{r}$ and the running propagation direction $\hat{\mathbf{d}}^\prime_r$, which always reflects the direction just travelled:
\begin{equation}
\begin{aligned}
\hat{\mathbf{d}}_r &= \widehat{\mathbf{p}^{*}-\mathbf{p}_r},\\
\mathbf{p}^{*} &= \operatorname*{arg\,min}_{\mathbf{p}\in \mathcal{P}} \angle\big(\mathrm{Rot}(\varphi)\,\hat{\mathbf{d}}^\prime_r, \widehat{\mathbf{p} - \mathbf{p}_{r}}\big),\\
\hat{\mathbf{d}}^\prime_r &= \widehat{\mathbf{p}_{r} - \mathbf{p}^\prime_{r}}
\label{eq:trace}
\end{aligned}
\end{equation}
where $\varphi$ is a fixed direction offset, set to $45^\circ$. The search behaves like a radar sweep: $\varphi$ rotates the searching direction outward from the marker array, and $\mathbf{p}^{*}$ is the first marker the sweep encounters.
 
Moreover, markers on the outermost ring are not coded directly, since the whole array may carry an overall offset from sliding motion. The offset of the centre of the outermost ring is applied to $\mathbf{p}_r$ to recompute the starting marker. The remaining markers simply need to be shifted as a whole instead of being re-encoded.

\begin{algorithm}[]
\caption{Canonical Marker Coding (CMC)}
\label{alg:grc}
\begin{algorithmic}[1]
\Require positions $\mathbf{P}$, number of ring count $l$, the empty coding index of each ring $\mathcal{L}$
\Ensure sorted index list $\mathcal{O}$

\State Searching the starting marker of ring $R_l$
\Comment{\eqref{eq:grc} with \eqref{eq:start}}
\State Tracing the markers on $R_l$
\Comment{\eqref{eq:grc} with \eqref{eq:trace}}
\State Calculate the geometric centre of $R_l$ and then re-coding $\mathcal{L}_l$.
\State Append $\mathcal{L}_l$ to $\mathcal{O}$
\For{$\ell = l-1$ \textbf{down to} $1$}
    \State Searching the starting marker of ring $R_\ell$
    \Comment{\eqref{eq:grc} with \eqref{eq:start}}
    \State Tracing the markers on $R_\ell$
    \Comment{\eqref{eq:grc} with \eqref{eq:trace}}
    \State Append $\mathcal{L}_\ell$ to $\mathcal{O}$
\EndFor
\State \Return $\mathcal{O}$
\end{algorithmic}
\end{algorithm}

\subsection{TacGNN Architecture}
\label{sec:gnn-architecture}
 

The key attribute of GNN is its implementation of every node aggregating information from their neighbours. This procedure is referred to as graph convolution (GC) within this framework. Within the proposed TacGNN, the GC operator, TacConv, is tailored specifically to marker features in marker-VBTS. Its function can be expressed as:
\begin{equation}
  \mathbf{x}_i^{\prime} = \bigoplus_{j \in \mathcal{N}(i)} \phi_{\boldsymbol{\Theta}} \big( \mathbf{x}_i, \mathbf{p}_j - \mathbf{p}_i \big)
  \label{eq:TacGNN}
\end{equation}
where $\mathbf{x}_i$ is the feature vector of the node itself. $\mathbf{p}_j - \mathbf{p}_i$ is inspired by PointNetConv~\cite{qi2017pointnet}, which always retains a dimension of 2, keeping the geometric deformation signal explicit. TacConv uses the minimum number of MLPs; only $\phi_{\boldsymbol{\Theta}}$ is a single-layer MLP. $\bigoplus$ is the permutation-invariant aggregation, which can be chosen from max, mean and add aggregation.

Hyperparameters for TacGNN are optimised with Hyperopt \cite{bergstra2013making} over the space summarised in Table~\ref{tab:hyperopt-search}. The searching spaces include the aggregation method $\bigoplus$ in message passing, the pooling function in graph readout, the multi-layer fusion method, and the classic searching spaces used in previous TacTip model optimisation \cite{lepora2020optimal}. The configurations of the dimensions of both GC hidden layers and FC hidden layers are also included in searching spaces. 
The baseline and optimised configuration of hyperparameters are listed in Table~\ref{tab:baseline-optimised}. The overall model structure after optimisation is shown in Fig.~\ref{fig:model}. We also randomly dropped up to two markers along with their corresponding edges in the graph as a data augmentation strategy during training. Marker-dropout augmentation was included to improve resilience to occasional blob-detection failures. However, input features, aggregation method and global pooling function are not investigated in previous studies, and hyperparameter configurations are not optimised for the marker-VBTS case. Therefore, we designed four types of experiments to search and evaluate the best architecture and hyperparameters of the model:

\begin{figure}[]
    \centering
    \includegraphics[width=3.3in]{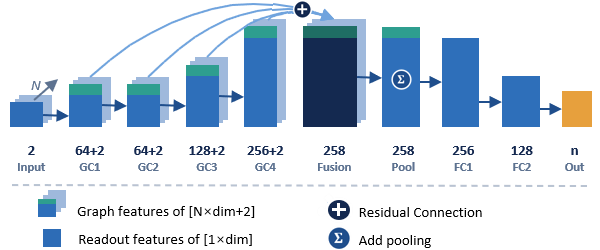}
    \caption{Architecture of the proposed TacGNN model. Four GC layers transform the $N$ markers' 2D positions into high dimension features. "+2" denotes the concatenation of geometric deformation at every GC operator (Eq.~\ref{eq:TacGNN}). Residual connections fuse these features into a graph representation, which is readout via an add-pooling operation, and passed through two FC layers to produce the final $n$ pose predictions.}
    \label{fig:model}
\end{figure}

\subsubsection{Comparison of models}
The proposed TacGNN is compared with the Tac-VGNN model \cite{fan2023tacvgnn}, an important step in bringing GNNs to marker-VBTS pose estimation, which uses marker locations and the area of Voronoi cells; an optimised CNN model for TacTip applications \cite{lepora2020optimal} and a simple FCN model using marker location. Since the original configuration of Tac-VGNN was not optimised, our comparison includes both its original and optimised configurations.

\subsubsection{Ablation study of GC operators}
The proposed GC operator, TacConv, is compared against the existing operators including GCNConv, EdgeConv~\cite{wang2019dynamic}, PointNetConv. GCNConv is the one employed in Tac-VGNN, while EdgeConv and PointNetConv are popular in 3D cloud reasoning and have structures similar to that of the TacConv. The marker position is selected as the input feature and the architecture configurations are consistent with the baseline model.

\subsubsection{Ablation study of input node features}
The three candidate node features are the marker position, the marker area generated by Voronoi, and the relative marker position with respect to the initial non-contact state. EdgeConv is used to compare these features, as it has excellent representational capability but does not rely on explicit positional inputs. 

\subsubsection{Ablation study of graph construction}
Two dynamic graph construction methods, Delaunay and kNN, are compared with the proposed fixed graph construction with marker coding method, using the TacGNN model with the baseline configuration.

\begin{table}[]
\centering
\caption{\upshape Searching spaces used to optimise TacGNN hyperparameters}
\label{tab:hyperopt-search}
\begin{tabular}{lll}
\toprule
\textbf{Parameter} & \textbf{Range} & \textbf{Distribution} \\
\midrule
GC hidden layers & Dimensions from 16 to 256.        & Uniform \\
FC hidden layers & Dimensions from 512 to 64.  & Uniform \\
Aggregation method & $\{\mathrm{add}, \mathrm{mean}, \mathrm{max}\}$ & Uniform \\
Pooling function & $\{\mathrm{add}, \mathrm{mean}, \mathrm{max}\}$  & Uniform \\
Multi-layer fusion & $\{\mathrm{Residual}, \mathrm{Concat}, \mathrm{None}\}$  & Uniform \\
Activation  & $\{\mathrm{ReLU}, \mathrm{LeakyReLU}, \mathrm{ELU}\}$ & Uniform \\
L2 regularisation & $\{10^{-6}, 10^{-5}, \dots , 10^{-2}\}$ & Uniform \\
Dropout coefficient & $\{0, 0.05, 0.1, \dots , 0.3\}$ & Uniform \\
Batch size & $\{32, 64, 128\}$ & Uniform \\
\bottomrule
\end{tabular}
\end{table}

\begin{table}[]
\centering
\caption{\upshape Baseline hyperparameters are the original configuration used by Tac-VGNN, which are also adopted as the baseline configuration for TacGNN. The optimised one is TacGNN's configuration after hyperparameter optimisation.}
\label{tab:baseline-optimised}
\begin{tabular}{lll}
\toprule
\textbf{Hyperparameters} & \textbf{Baseline config.} & \textbf{Optimised config.} \\
\midrule
GC hidden layers      & [16, 32, 48, 64, 96]  & [64, 64, 128, 256] \\
FC hidden layers      & [128, 96] & [256, 128] \\
Aggregation method    & Mean & Add \\
Pooling function      & Add & Add \\
Multi-layer fusion    & Concatenation & Residual \\
Activation            & LeakyRelu & Elu \\
L2 regularization     & 1e-6 & 1e-5 \\
Dropout coefficient   & 0.0 & 0.05 \\
Batch size            & 128 & 64 \\
\bottomrule
\end{tabular}
\end{table}

\section{Results}\label{sec:results}

\subsection{Analysis of Marker coding performance}

\begin{figure}[]
    \centering
    \includegraphics[width=3.3in]{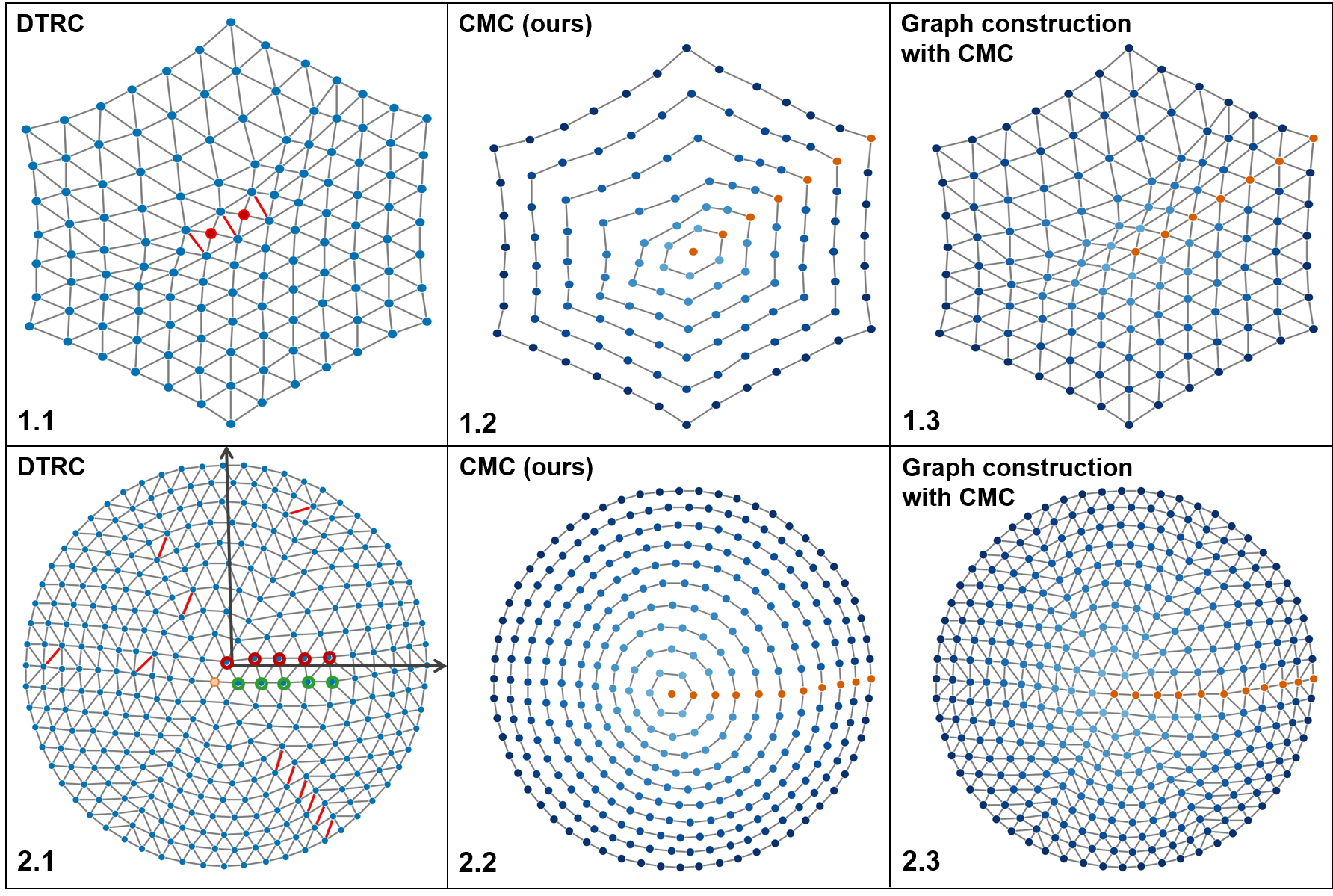}
    \caption{Two samples from the ABB-Edge dataset and the UR-Surf dataset. Three columns illustrate the failure cases of DTRC, the visualised results of the proposed Canonical Marker Coding (CMC) including rings and each ring's starting marker, and the edge graphs formed by mapping the encoded markers onto the fixed graphs.(1.1) The red point has only four neighbours, and the red edges differ from the normal graph; (2.1) The red point lies closer to the x-axis and is therefore mistaken for the ring's starting marker, whereas the correct ones are marked in green.}
    \label{fig:sorting_comparison}
\end{figure}

\begin{table}[]
\centering
\caption{\upshape Comparison of marker coding methods across the four dataset configurations: ABB--Edge ($N=127$), ABB--Surf ($N=127$), UR--Sph ($N=217$), UR--Surf ($N=331$). Reference (Ref.) marks whether a method needs an initialised reference frame (\Checkmark) or none (\XSolidBrush). Each dataset cell stacks coding success rate (\%, top) over per-frame processing time (ms, bottom).}
\label{tab:tracking}
\footnotesize
\begin{tabular}{llcccc}
\toprule
Method & Ref. & ABB--Edge & ABB--Surf & UR--Sph & UR--Surf \\
\midrule
\textbf{CMC (ours)}          & \XSolidBrush & \makecell{100.00\\0.66} & \makecell{100.00\\0.67} & \makecell{100.00\\1.13}  & \makecell{100.00\\1.69}  \\
\midrule
DTRC~\cite{lu2025stereotactip}              & \XSolidBrush & \makecell{99.89\\2.09} & \makecell{100.00\\2.08} & \makecell{100.00\\2.84} & \makecell{98.72\\4.16} \\
\bottomrule
\end{tabular}
\end{table}

\begin{figure}[]
    \centering
    \includegraphics[width=3.3in]{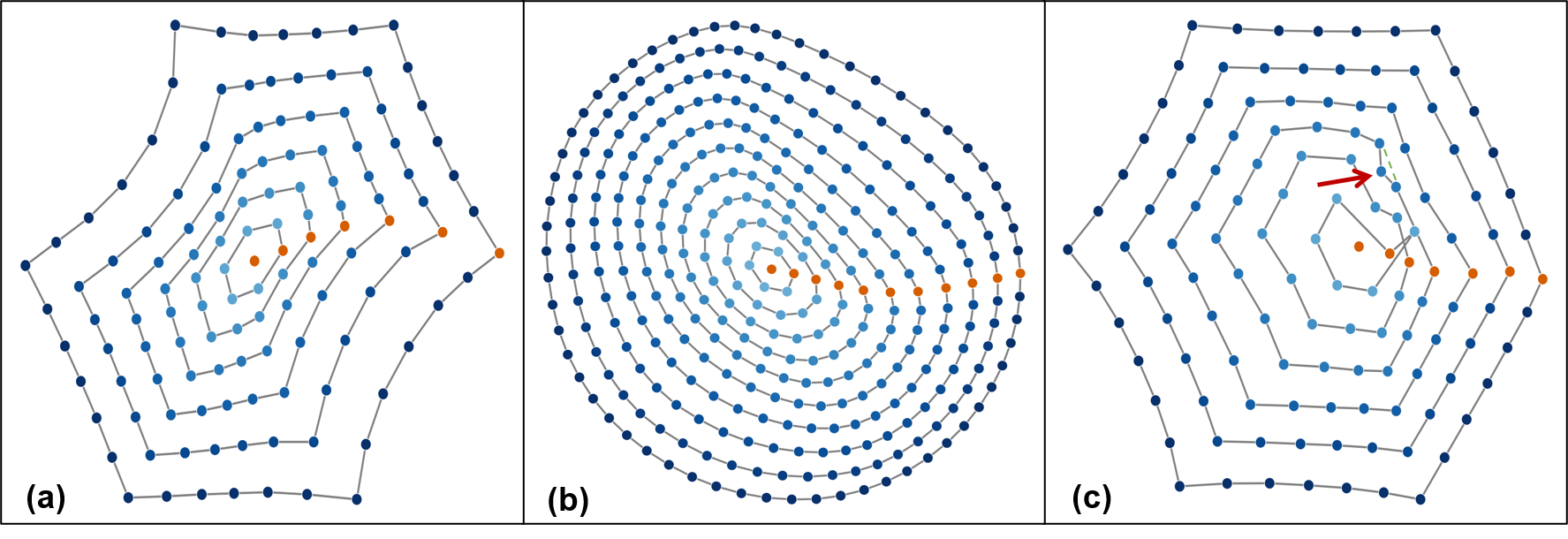}
    \caption{(a) and (b): In large deformations simulated by multi-finger pinching, the structure of rings can still be successfully constructed. (c): The proposed Canonical Marker Coding (CMC) fails only when ring hierarchies overlap caused by rare and highly localized pinching: the marker indicated by the red arrow has penetrated its outer ring. The orange highlight the starting markers of each ring.}
    \label{fig:graph_results}
\end{figure}

Table~\ref{tab:tracking} reports success rate alongside per-frame processing time for the marker coding methods. The proposed CMC method achieved perfect coding accuracy on all evaluated datasets, which showcases perfect robustness while DTRC may fail in some conditions (Fig.~\ref{fig:sorting_comparison}). CMC is also the faster of the two, completing in $0.66\,\mathrm{ms}$ to $1.69\,\mathrm{ms}$ which is almost 3 times faster than DTRC. Compared to the related methods, such as sparse optical flow and nearest-neighbour matching, CMC does not rely on past successful tracking, so there will be no accumulation of errors. It remains robust to rare, large-deformation scenarios outside the datasets. The only one failure mode we identify is highly localized pinching, which causes adjacent rings to overlap, but this condition was not observed in the four evaluated datasets, even in severe deformations (Fig.~\ref{fig:graph_results}).

\subsection{Performance of TacGNN}
\subsubsection{Model comparisons}
\begin{figure}[]
    \centering
    \includegraphics[width = 0.49\textwidth]{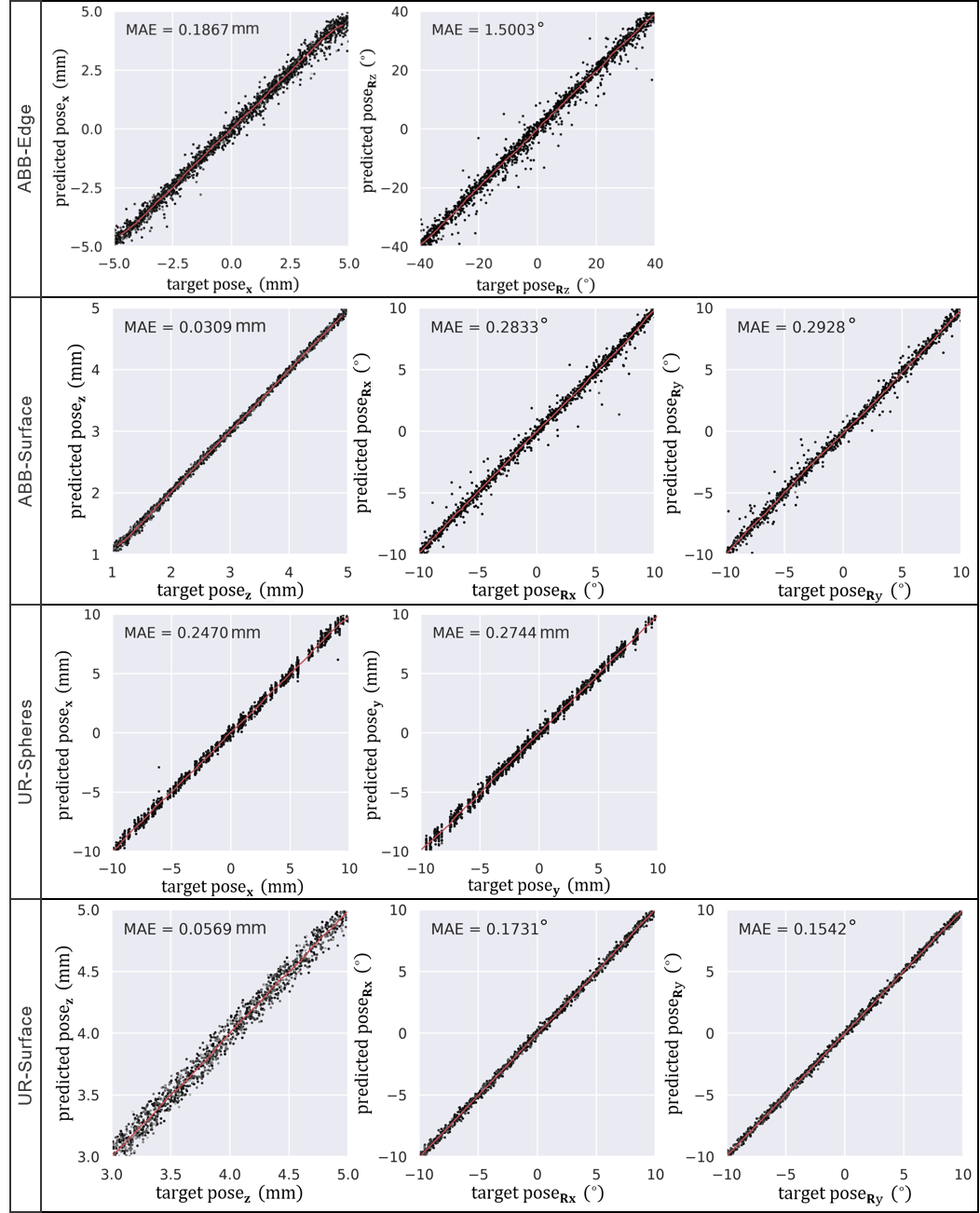}
    \caption{Example scatter plots displaying the predicted vs. ground truth value for TacGNN on each dataset. Points closer to the diagonal represent smaller errors, and the mean absolute errors (MAEs) are also reported. }
    \label{fig:regression}
\end{figure}

In the comparison of GNN models across four datasets, the proposed TacGNN model, whose example regression plots are shown in Fig.~\ref{fig:regression}, consistently achieves lower MAE than both Tac-VGNN variants (original and optimised) on every pose dimension (Table~\ref{tab:model_comparison}): on the UR-Surf dataset, for example, its rotational errors for $R_x$ and $R_y$ are $0.18^{\circ}$ and $0.17^{\circ}$ respectively, better than Tac-VGNN-optimised ($0.27^{\circ}$/$0.25^{\circ}$) and Tac-VGNN-original ($0.35^{\circ}$/$0.29^{\circ}$), confirming the stable improvement of the proposed GNN architecture. Compared with the CNN and FCN models, TacGNN trails only in two cases: by a small margin behind CNN on the rotation metrics for ABB-Surf ($0.29^{\circ}$/$0.29^{\circ}$ vs.\ 
$0.27^{\circ}$/$0.27^{\circ}$), and by a marginal gap behind FCN on UR-Sph ($0.24$/$0.27\,\mathrm{mm}$ vs.\ 
$0.24$/$0.25\,\mathrm{mm}$). However, considering all four datasets together, TacGNN achieves the best predictive performance. 

\begin{table*}[]
\centering
\caption{\upshape Contact-pose estimation accuracy (MAE$\,\pm\,$std) across the four datasets. Training time is reported in seconds per epoch (s/epoch).}
\label{tab:model_comparison}
\footnotesize
\resizebox{\linewidth}{!}{%
\begin{tabular}{llccccccc}
\toprule
Dataset & Model & $x$ (mm) & $y$ (mm) & $z$ (mm) & $R_x$ ($^\circ$) & $R_y$ ($^\circ$) & $R_z$ ($^\circ$) & Time (s/epoch) \\
\midrule
\multirow{5}{*}{ABB--Edge}
 & TacGNN (ours)  & \textbf{0.195$\pm$0.008} & -- & -- & -- & -- & \textbf{1.578$\pm$0.067}   & 5.180 \\
 & Tac-VGNN (orig.)   & 0.230$\pm$0.009 & -- & -- & -- & -- & 1.936$\pm$0.052 & 1.207 \\
 & Tac-VGNN (opt.)   & 0.225$\pm$0.004 & -- & -- & -- & -- & 1.804$\pm$0.050 & 4.090 \\
 & FCN   & 0.208$\pm$0.008 & -- & -- & -- & -- & 1.725$\pm$0.140 & 0.392 \\
 & CNN   & 0.224$\pm$0.006 & -- & -- & -- & -- & 1.600$\pm$0.038 & 16.879 \\
\midrule
\multirow{5}{*}{ABB--Surf}
 & TacGNN (ours) & -- & -- & \textbf{0.035$\pm$0.007} & 0.308$\pm$0.021 & 0.314$\pm$0.024 & -- & 5.179 \\
 & Tac-VGNN (orig.)   & -- & -- & 0.041$\pm$0.003 & 0.421$\pm$0.027 & 0.418$\pm$0.031 & -- & 1.184 \\
 & Tac-VGNN (opt.)   & -- & -- & 0.045$\pm$0.007 & 0.439$\pm$0.060 & 0.453$\pm$0.059 & -- & 4.038 \\
 & FCN   & -- & -- & 0.044$\pm$0.002 & 0.446$\pm$0.055 & 0.436$\pm$0.039 & -- & 0.416 \\
 & CNN   & -- & -- & 0.039$\pm$0.009 & \textbf{0.293$\pm$0.098} & \textbf{0.290$\pm$0.029} & -- & 17.073 \\
\midrule
\multirow{5}{*}{UR--Sph}
 & TacGNN (ours)   & 0.244$\pm$0.020 & 0.268$\pm$0.018 & -- & -- & -- & -- & 3.951 \\
 & Tac-VGNN (orig.)   & 0.272$\pm$0.013 & 0.300$\pm$0.019 & -- & -- & -- & -- & 0.855 \\
 & Tac-VGNN (opt.)   & 0.259$\pm$0.014 & 0.292$\pm$0.028 & -- & -- & -- & -- & 2.958 \\
 & FCN   & \textbf{0.236$\pm$0.011} & \textbf{0.252$\pm$0.012} & -- & -- & -- & -- & 0.257 \\
 & CNN   & 0.319$\pm$0.058 & 0.333$\pm$0.079 & -- & -- & -- & -- & 7.632 \\
\midrule
\multirow{5}{*}{UR--Surf}
 & TacGNN (ours)   & -- & -- & 0.057$\pm$0.002 & \textbf{0.183$\pm$0.019} & \textbf{0.169$\pm$0.029} & -- & 5.972 \\
 & Tac-VGNN (orig.)   & -- & -- & 0.065$\pm$0.009 & 0.346$\pm$0.111 & 0.288$\pm$0.071 & -- & 1.247 \\
 & Tac-VGNN (opt.)   & -- & -- & 0.060$\pm$0.005 & 0.269$\pm$0.061 & 0.246$\pm$0.119 & -- & 4.463 \\
 & FCN   & -- & -- & \textbf{0.055$\pm$0.002} & 0.210$\pm$0.036 & 0.195$\pm$0.017 & -- & 0.278 \\
 & CNN   & -- & -- & 0.064$\pm$0.005 & 0.265$\pm$0.036 & 0.262$\pm$0.050 & -- & 8.531 \\
\bottomrule
\end{tabular}%
}
\end{table*}

\begin{table*}[]
\centering
\caption{\upshape Ablation study on GC operator, input node feature, and graph construction, under the baseline hyperparameter configuration (MAE$\,\pm\,$std) across the four datasets. Training time is reported in seconds per epoch (s/epoch). The baseline TacGNN configuration uses a combination of TacConv, absolute position features, and a fixed graph, without the optimised hyperparameter settings.}
\label{tab:ablation}
\scriptsize
\resizebox{\linewidth}{!}{%
\begin{tabular}{llcccccccc}
\toprule
Dataset & Ablation axis & Value & $x$ (mm) & $y$ (mm) & $z$ (mm) & $R_x$ ($^\circ$) & $R_y$ ($^\circ$) & $R_z$ ($^\circ$) & Time (s/epoch) \\
\midrule
\multirow{9}{*}{ABB--Edge}
 & \multicolumn{2}{l}{TacGNN Baseline} & 0.224$\pm$0.014 & -- & -- & -- & -- & 1.999$\pm$0.238& 1.884 \\
 \cmidrule(lr){2-10}
 & \multirow{3}{*}{GC operator} & GCNConv & 0.241$\pm$0.015 & -- & -- & -- & -- & 2.072$\pm$0.046 & 1.402 \\
 & & EdgeConv & 0.230$\pm$0.033 & -- & -- & -- & -- & 2.020$\pm$0.157 & 2.282 \\
 & & PointNetConv & 0.231$\pm$0.008 & -- & -- & -- & -- & 2.133$\pm$0.123 & 2.130 \\
 \cmidrule(lr){2-10}
 & \multirow{2}{*}{Input feature} & Voronoi area & 0.532$\pm$0.128 & -- & -- & -- & -- & 4.658$\pm$0.291 & 1.896 \\
 & & Relative pos. & 0.313$\pm$0.015 & -- & -- & -- & -- & 2.471$\pm$0.095 & 1.879 \\
 \cmidrule(lr){2-10}
 & \multirow{2}{*}{Dynamic graph} & Delaunay & 0.247$\pm$0.020 & -- & -- & -- & -- & 2.204$\pm$0.378 & 1.821 \\
 & & kNN & 0.250$\pm$0.010 & -- & -- & -- & -- & 2.322$\pm$0.454 & 1.958 \\
\midrule
\multirow{9}{*}{ABB--Surf}
 & \multicolumn{2}{l}{TacGNN Baseline}   & -- & -- & 0.042$\pm$0.002 & 0.433$\pm$0.040 & 0.427$\pm$0.026 & --  & 1.882 \\
 \cmidrule(lr){2-10}
 & \multirow{3}{*}{GC operator} & GCNConv & -- & -- & 0.045$\pm$0.005 & 0.477$\pm$0.047 & 0.481$\pm$0.037 & -- & 1.391 \\
 & & EdgeConv & -- & -- & 0.043$\pm$0.007 & 0.436$\pm$0.041 & 0.462$\pm$0.074 & -- & 2.271 \\
 & & PointNetConv & -- & -- & 0.041$\pm$0.003 & 0.459$\pm$0.037 & 0.477$\pm$0.037 & -- & 2.111 \\
 \cmidrule(lr){2-10}
 & \multirow{2}{*}{Input feature} & Voronoi area & -- & -- & 0.490$\pm$0.094 & 4.785$\pm$0.252 & 7.585$\pm$3.119 & -- & 1.925 \\
 & & Relative pos. & -- & -- & 0.070$\pm$0.003 & 0.740$\pm$0.050 & 0.761$\pm$0.045 & -- & 1.879 \\
 \cmidrule(lr){2-10}
 & \multirow{2}{*}{Dynamic graph} & Delaunay & -- & -- & 0.048$\pm$0.001 & 0.507$\pm$0.053 & 0.495$\pm$0.020 & -- & 1.878 \\
 & & kNN & -- & -- & 0.048$\pm$0.002 & 0.514$\pm$0.053 & 0.491$\pm$0.027 & -- & 1.981 \\
\midrule
\multirow{9}{*}{UR--Sph}
 & \multicolumn{2}{l}{TacGNN Baseline} & 0.277$\pm$0.014 & 0.312$\pm$0.015 & -- & -- & -- & -- & 1.467 \\
 \cmidrule(lr){2-10}
 & \multirow{3}{*}{GC operator} & GCNConv & 0.312$\pm$0.035 & 0.344$\pm$0.062 & -- & -- & -- & -- & 1.035 \\
 & & EdgeConv & 0.286$\pm$0.009 & 0.304$\pm$0.015 & -- & -- & -- & -- & 1.782 \\
 & & PointNetConv & 0.278$\pm$0.008 & 0.317$\pm$0.007 & -- & -- & -- & -- & 1.621 \\
 \cmidrule(lr){2-10}
 & \multirow{2}{*}{Input feature} & Voronoi area & 4.835$\pm$0.176 & 10.849$\pm$1.290 & -- & -- & -- & -- & 1.463 \\
 & & Relative pos. & 0.311$\pm$0.016 & 0.292$\pm$0.015 & -- & -- & -- & -- & 1.458 \\
 \cmidrule(lr){2-10}
 & \multirow{2}{*}{Dynamic graph} & Delaunay & 0.288$\pm$0.019 & 0.329$\pm$0.021 & -- & -- & -- & -- & 1.335 \\
 & & kNN & 0.354$\pm$0.008 & 0.398$\pm$0.006 & -- & -- & -- & -- & 1.462 \\
\midrule
\multirow{9}{*}{UR--Surf}
 & \multicolumn{2}{l}{TacGNN Baseline} & -- & -- & 0.063$\pm$0.002 & 0.320$\pm$0.021 & 0.303$\pm$0.019 & -- & 2.124 \\
 \cmidrule(lr){2-10}
 & \multirow{3}{*}{GC operator} & GCNConv & -- & -- & 0.063$\pm$0.002 & 0.281$\pm$0.020 & 0.257$\pm$0.012 & -- & 1.437 \\
 & & EdgeConv & -- & -- & 0.064$\pm$0.002 & 0.339$\pm$0.019 & 0.347$\pm$0.054 & -- & 2.647 \\
 & & PointNetConv & -- & -- & 0.064$\pm$0.002 & 0.308$\pm$0.018 & 0.294$\pm$0.021 & -- & 2.396 \\
 \cmidrule(lr){2-10}
 & \multirow{2}{*}{Input feature} & Voronoi area & -- & -- & 0.972$\pm$0.327 & 10.378$\pm$0.043 & 10.662$\pm$0.001 & -- & 2.138 \\
 & & Relative pos. & -- & -- & 0.126$\pm$0.010 & 0.821$\pm$0.009 & 0.845$\pm$0.012 & -- & 2.154 \\
 \cmidrule(lr){2-10}
 & \multirow{2}{*}{Dynamic graph} & Delaunay & -- & -- & 0.065$\pm$0.004 & 0.350$\pm$0.019 & 0.337$\pm$0.015 & -- & 2.109 \\
 & & kNN & -- & -- & 0.065$\pm$0.004 & 0.410$\pm$0.036 & 0.374$\pm$0.019 & -- & 2.269 \\
\bottomrule
\end{tabular}%
}
\end{table*}

\begin{table*}[]
\centering
\caption{\upshape The full-pipeline per-stage runtime (ms/frame, on ABB-Edge dataset) and the stage composition of Tac-VGNN (original), TacGNN and CNN model. All the stages run on CPU. \Checkmark marks that a procedure is used by that model's pipeline; blank marks that it is not.}
\label{tab:pipeline_efficiency}
\footnotesize
\resizebox{\linewidth}{!}{%
\begin{tabular}{lcccccccccccc}
\toprule
\multirow{2}{*}{Stages} & \multicolumn{2}{c}{Image preprocessing}
  & \multirow{2}{*}{\shortstack{Marker\\detection}} & \multirow{2}{*}{\shortstack{CMC}}
  & \multicolumn{2}{c}{Dynamic graph} & \multirow{2}{*}{\shortstack{Voronoi\\areas}}
  & \multicolumn{3}{c}{Model inference} & \multirow{2}{*}{\shortstack{Throughput\\(FPS)}} \\
 \cmidrule(lr){2-3} \cmidrule(lr){6-7} \cmidrule(lr){9-11}
 & GNN & CNN & & & fixed & dynamic & & Tac-VGNN & TacGNN & CNN & \\
\midrule
Time (ms/frame) & 0.088 & 0.268
& 0.464 & 0.669 & 4.580 & 2.597 & 4.123 & 2.114 & 2.633 & 3.617 & -- \\
\midrule
Tac-VGNN    & \Checkmark &   
& \Checkmark &   &   & \Checkmark & \Checkmark & \Checkmark &  & & 106 \\
TacGNN & \Checkmark &   
& \Checkmark & \Checkmark & \Checkmark$^{*}$ &   &   &   & \Checkmark & & 260 \\
CNN & & \Checkmark
& & & & & & & & \Checkmark & 257 \\
\bottomrule
\end{tabular}%
}
\vspace{2pt}
{\footnotesize $^{*}$One-time generation only; not frame-by-frame.\par}
\end{table*}

\subsubsection{Ablation studies}
The baseline configuration shown in Table~\ref{tab:baseline-optimised} is chosen for the ablation study. As shown in Table~\ref{tab:ablation}, the proposed TacGNN model achieved the lowest, or near-lowest, MAE across all four benchmark datasets, confirming that the proposed GC operator TacConv, along with positional input features, and a fixed pre-constructed graph are well-suited to the pose estimation task in marker-VBTS. Compared with EdgeConv and PointNetConv, TacConv demonstrates a clear performance advantage on the ABB datasets and a similar performance on the UR datasets. However, TacConv achieves substantially higher computational efficiency ($\approx1.9\,\mathrm{s}/\mathrm{epoch}$) than these two GC operators. Compared with GCNConv which is used by Tac-VGNN, the performance advantage of TacConv is significant in two ABB datasets and the UR-Sph dataset.

The ablation study on the input features shows that this axis has a substantially greater impact on accuracy than the other factors. Replacing the baseline's position features with Voronoi-cell area features catastrophically degraded performance, increasing the translation MAE by more than $2\times$ in the ABB-Edge dataset, and by more than $10\times$ in the other three datasets, indicating that the area feature alone cannot substitute for the spatial information carried by marker locations. Using relative positions that differ from the baseline's absolute position also decreases accuracy, though far less severely, underscoring that the absolute positional encoding is important. The graph construction method had comparatively modest effects, where replacing the baseline's fixed graph construction and marker coding method with dynamic Delaunay triangulation or kNN graph construction, produced small but consistent degradations (roughly $5$--$15\%$ across metrics).

\subsection{Analysis of pipeline efficiency}

Table~\ref{tab:pipeline_efficiency} breaks down the average per-frame processing time of each pipeline stage using ABB-Edge dataset and compares the resulting real-time throughput of TacGNN, Tac-VGNN and CNN model. CNN inference is the slowest of the three models ($3.62\,\mathrm{ms}$), but because it requires no separate marker-processing stage, its overall pipeline throughput is $257\,\mathrm{FPS}$. Both GNN pipelines share the same image-preprocessing stage ($0.088\,\mathrm{ms}$) and use CC labelling for marker detection ($0.464\,\mathrm{ms}$). Thereafter, Tac-VGNN reconstructs the graph topology dynamically at every frame and additionally computes Voronoi-cell areas as an input feature, giving a total per-frame cost of approximately $9.4\,\mathrm{ms}$ and an overall throughput of $106\,\mathrm{FPS}$. TacGNN instead inserts a lightweight CMC sorting procedure ($0.67\,\mathrm{ms}$) and relies on a graph built once, yielding an overall throughput of $260\,\mathrm{FPS}$, which is much faster than the Tac-VGNN pipeline and slightly outpaces the CNN pipeline. The results also show that eliminating per-frame graph construction and feature selection is the principal source of the proposed pipeline's efficiency gain. It is worth noting that the results shown are only for the ABB-Edge dataset; in practice, CNN throughput is affected by image resolution, whereas GNN throughput is affected by both image resolution and the number of markers. Even on the UR-Surf dataset, which has the largest number of markers, TacGNN still achieves a throughput of over $200\,\mathrm{FPS}$.

\section{Discussion and Conclusion} \label{sec:discussion_conclusion}
We proposed an efficient graph-based approach to marker-VBTS processing, which includes an innovative CMC marker sorting algorithm and a TacGNN model. CMC encodes the marker array from a single frame, tolerates large deformations, and runs at $0.67$--$1.69\,\mathrm{ms}$ speed, depending on the number of markers. It is readily applicable to other tasks such as marker tracking and registration as well. TacGNN is a GNN model optimised for marker-based tactile images, using a new TacConv operator. We validated TacGNN with TacTip sensors across four datasets spanning three contact types, and covering three marker array designs. Comparisons and ablation studies showcase that the proposed marker-VBTS processing improves prediction accuracy and increases overall pipeline throughput.

It is interesting to note that the proposed TacConv (Eq.~\ref{eq:TacGNN}) is the one whose function is more similar to the FCN model compared to other GC operators. We also tried different combinations of node feature vectors ($\mathbf{x}_i, \mathbf{x}_j$) and geometric deformation vectors ($\mathbf{p}_j - \mathbf{p}_i, \mathbf{x}_j - \mathbf{x}_i$), and TacConv achieved the best result among them. Meanwhile, the simple FCN model achieves good results, and the absolute position of markers holds more information for pose estimation than the other features tested; however, feature quality still affects accuracy considerably. For example, the Voronoi-cell area feature in our dataset introduces additional noise, and much of the information it carries is already implicit in the marker positions themselves, so the resulting improvement in accuracy is limited. Therefore, extending GNN models to predict other tactile properties will require jointly optimising feature selection, feature quality, and the GC operator. Moreover, TacGNN's accuracy relative to the CNN baseline suggests that hidden features such as marker shape, which image-based methods implicitly encode, are not necessary for accurate pose estimation. This could help address the problem of transferring models across sensor types \cite{li2025classification}. We also applied markers dropout during training; although we did not formally evaluate its effectiveness, the unobservable decrease in accuracy suggests TacGNN remains robust when markers are lost or undetected, which could offer a solution to the issue raised in \cite{li2023marker}. Overall, our work demonstrates that graph-based processing is an efficient approach for marker-VBTS pose estimation, with potential both for further exploration of marker feature representation and for extension to broader tactile-sensing tasks.








\bibliographystyle{ieeetr} 
\bibliography{references}

@article{kamiyama2005vision,
  title={Vision-based sensor for real-time measuring of surface traction fields},
  author={Kamiyama, Kazuto and Vlack, Kevin and Mizota, Terukazu and Kajimoto, Hiroyuki and Kawakami, K and Tachi, Susumu},
  journal={IEEE Computer Graphics and Applications},
  volume={25},
  number={1},
  pages={68--75},
  year={2005},
  publisher={IEEE}
}

@article{wang2019dynamic,
  title={Dynamic graph cnn for learning on point clouds},
  author={Wang, Yue and Sun, Yongbin and Liu, Ziwei and Sarma, Sanjay E and Bronstein, Michael M and Solomon, Justin M},
  journal={ACM Transactions on Graphics (tog)},
  volume={38},
  number={5},
  pages={1--12},
  year={2019},
  publisher={Acm New York, NY, USA}
}

@inproceedings{qi2017pointnet,
  title={Pointnet: Deep learning on point sets for 3d classification and segmentation},
  author={Qi, Charles R and Su, Hao and Mo, Kaichun and Guibas, Leonidas J},
  booktitle={Proceedings of the IEEE conference on computer vision and pattern recognition},
  pages={652--660},
  year={2017}
}

@article{kipf2016semi,
  title={Semi-supervised classification with graph convolutional networks},
  author={Kipf, Thomas N and Welling, Max},
  journal={arXiv preprint arXiv:1609.02907},
  year={2016}
}

@article{lepora2021soft,
  title={Soft biomimetic optical tactile sensing with the TacTip: A review},
  author={Lepora, Nathan F},
  journal={IEEE Sensors Journal},
  volume={21},
  number={19},
  pages={21131--21143},
  year={2021},
  publisher={IEEE}
}

@article{kappassov2015tactile,
  title={Tactile sensing in dexterous robot hands},
  author={Kappassov, Zhanat and Corrales, Juan-Antonio and Perdereau, V{\'e}ronique},
  journal={Robotics and Autonomous Systems},
  volume={74},
  pages={195--220},
  year={2015},
  publisher={Elsevier}
}

@article{ward2018tactip,
  title={The tactip family: Soft optical tactile sensors with 3d-printed biomimetic morphologies},
  author={Ward-Cherrier, Benjamin and Pestell, Nicholas and Cramphorn, Luke and Winstone, Benjamin and Giannaccini, Maria Elena and Rossiter, Jonathan and Lepora, Nathan F},
  journal={Soft robotics},
  volume={5},
  number={2},
  pages={216--227},
  year={2018},
  publisher={SAGE Publications Sage CA: Los Angeles, CA}
}

@article{li2023marker,
  title={Marker displacement method used in vision-based tactile sensors—From 2-D to 3-D: A review},
  author={Li, Mingxuan and Li, Tiemin and Jiang, Yao},
  journal={IEEE Sensors Journal},
  volume={23},
  number={8},
  pages={8042--8059},
  year={2023},
  publisher={IEEE}
}

@article{li2025classification,
  title={Classification of vision-based tactile sensors: A review},
  author={Li, Haoran and Lin, Yijiong and Lu, Chenghua and Yang, Max and Psomopoulou, Efi and Lepora, Nathan F},
  journal={IEEE Sensors Journal},
  year={2025},
  publisher={IEEE}
}

@article{lepora2020optimal,
  title={Optimal deep learning for robot touch: Training accurate pose models of 3D surfaces and edges},
  author={Lepora, Nathan F and Lloyd, John},
  journal={IEEE Robotics \& Automation Magazine},
  volume={27},
  number={2},
  pages={66--77},
  year={2020},
  publisher={IEEE}
}

@article{sajwani2023tactigraph,
  title={TactiGraph: An asynchronous graph neural network for contact angle prediction using neuromorphic vision-based tactile sensing},
  author={Sajwani, Hussain and Ayyad, Abdulla and Alkendi, Yusra and Halwani, Mohamad and Abdulrahman, Yusra and Abusafieh, Abdulqader and Zweiri, Yahya},
  journal={Sensors},
  volume={23},
  number={14},
  pages={6451},
  year={2023},
  publisher={MDPI}
}

@article{lu2025stereotactip,
  title={StereoTacTip: Vision-Based Tactile Sensing With Biomimetic Skin-Marker Arrangements},
  author={Lu, Chenghua and Tang, Kailuan and Hui, Xueming and Li, Haoran and Nam, Saekwang and Lepora, Nathan F},
  journal={IEEE/ASME Transactions on Mechatronics},
  year={2025},
  publisher={IEEE}
}

@article{gandhi2024head,
  title={Head tracking using an optical soft tactile sensing surface},
  author={Gandhi, Bhoomika and Mihaylova, Lyudmila and Dogramadzi, Sanja},
  journal={Frontiers in Robotics and AI},
  volume={11},
  pages={1410858},
  year={2024},
  publisher={Frontiers Media SA}
}

@inproceedings{abad2020low,
  title={Low-cost GelSight with UV markings: Feature extraction of objects using AlexNet and optical flow without 3D image reconstruction},
  author={Abad, Alexander C and Ranasinghe, Anuradha},
  booktitle={2020 IEEE international conference on robotics and automation (ICRA)},
  pages={3680--3685},
  year={2020},
  organization={IEEE}
}

@inproceedings{ma2019dense,
  title={Dense tactile force estimation using GelSlim and inverse FEM},
  author={Ma, Daolin and Donlon, Elliott and Dong, Siyuan and Rodriguez, Alberto},
  booktitle={2019 international conference on robotics and automation (ICRA)},
  pages={5418--5424},
  year={2019},
  organization={IEEE}
}

@inproceedings{dong2017improved,
  author    = {Dong, Siyuan and Yuan, Wenzhen and Adelson, Edward H.},
  title     = {Improved {GelSight} Tactile Sensor for Measuring Geometry and Slip},
  booktitle = {2017 IEEE/RSJ International Conference on Intelligent Robots and Systems (IROS)},
  pages     = {137--144},
  year      = {2017},
  publisher = {IEEE},
  doi       = {10.1109/IROS.2017.8202149}
}

@inproceedings{fan2022graph,
  author    = {Fan, Wen and Bo, Hongbo and Lin, Yijiong and Xing, Yifan and Liu, Weiru and Lepora, Nathan F. and Zhang, Dandan},
  title     = {Graph Neural Networks for Interpretable Tactile Sensing},
  booktitle = {2022 27th International Conference on Automation and Computing (ICAC)},
  pages     = {1--6},
  year      = {2022},
  publisher = {IEEE},
  doi       = {10.1109/ICAC55051.2022.9911130}
}

@inproceedings{gu2020tactilesgnet,
  author    = {Gu, Fuqiang and Sng, Weicong and Taunyazov, Tasbolat and Soh, Harold},
  title     = {{TactileSGNet}: A Spiking Graph Neural Network for Event-Based Tactile Object Recognition},
  booktitle = {2020 IEEE/RSJ International Conference on Intelligent Robots and Systems (IROS)},
  pages     = {9876--9882},
  year      = {2020},
  publisher = {IEEE},
  doi       = {10.1109/IROS45743.2020.9341421}
}

@inproceedings{pfaff2021learning,
  author    = {Pfaff, Tobias and Fortunato, Meire and Sanchez-Gonzalez, Alvaro and Battaglia, Peter W.},
  title     = {Learning Mesh-Based Simulation with Graph Networks},
  booktitle = {International Conference on Learning Representations (ICLR)},
  year      = {2021}
}

@inproceedings{fan2023tacvgnn,
  author    = {Fan, Wen and Yang, Max and Xing, Yifan and Lepora, Nathan F. and Zhang, Dandan},
  title     = {Tac-{VGNN}: A {V}oronoi Graph Neural Network for Pose-Based Tactile Servoing},
  booktitle = {2023 IEEE International Conference on Robotics and Automation (ICRA)},
  pages     = {10373--10379},
  year      = {2023},
  publisher = {IEEE}
}

@inproceedings{bergstra2013making,
  title={Making a science of model search: Hyperparameter optimization in hundreds of dimensions for vision architectures},
  author={Bergstra, James and Yamins, Daniel and Cox, David},
  booktitle={International conference on machine learning},
  pages={115--123},
  year={2013},
  organization={PMLR}
}

@article{scarselli2008graph,
  title={The graph neural network model},
  author={Scarselli, Franco and Gori, Marco and Tsoi, Ah Chung and Hagenbuchner, Markus and Monfardini, Gabriele},
  journal={IEEE transactions on neural networks},
  volume={20},
  number={1},
  pages={61--80},
  year={2008},
  publisher={IEEE}
}

\end{document}